\documentclass[conference]{IEEEtran}
\IEEEoverridecommandlockouts

\usepackage{cite}
\usepackage{amsmath,amssymb,amsfonts}
\usepackage{algorithmic}
\usepackage{graphicx}
\usepackage{textcomp}
\usepackage{xcolor}
\usepackage[hidelinks]{hyperref}
\def\BibTeX{{\rm B\kern-.05em{\sc i\kern-.025em b}\kern-.08em
    T\kern-.1667em\lower.7ex\hbox{E}\kern-.125emX}}

\makeatletter
\newcommand{\linebreakand}{%
  \end{@IEEEauthorhalign}
  \hfill\mbox{}\par
  \mbox{}\hfill\begin{@IEEEauthorhalign}
}
\makeatother

\newcommand{\IEEEcopyrightyear}{2026}
\IEEEaftertitletext{%
  \par\begingroup
  \noindent\begin{minipage}{\textwidth}
  \footnotesize
  \textit{Author's accepted manuscript. Accepted for publication at the
  2026 China Automation Congress (CAC). The version of record has not yet
  been published.}\par\smallskip
  \textcopyright~\IEEEcopyrightyear~IEEE. Personal use of this material is
  permitted. Permission from IEEE must be obtained for all other uses,
  in any current or future media, including reprinting/republishing this
  material for advertising or promotional purposes, creating new collective
  works, for resale or redistribution to servers or lists, or reuse of any
  copyrighted component of this work in other works.
  \end{minipage}\par
  \endgroup\vspace{1em}
}

\begin{document}

\title{A Two-Stage LLM-Driven Generalized Framework for Joint Order-Rack Optimization in RMFS}
 
\author{\IEEEauthorblockN{1\textsuperscript{st} Hao Chen}
\IEEEauthorblockA{\textit{School of Computer Science and Technology} \\
\textit{Beijing Institute of Technology}\\
Beijing, China \\
1120221813@bit.edu.cn}
\and
\IEEEauthorblockN{2\textsuperscript{nd} Jiayuan Li}
\IEEEauthorblockA{\textit{School of Automation} \\
\textit{Beijing Institute of Technology}\\
Beijing, China \\
lijiayuan@bit.edu.cn}
\and
\IEEEauthorblockN{3\textsuperscript{rd} Jiyu Yao}
\IEEEauthorblockA{\textit{School of Automation} \\
\textit{Beijing Institute of Technology}\\
Beijing, China \\
17603137072@163.com}
\linebreakand 
\IEEEauthorblockN{4\textsuperscript{th} Xiang Shi}
\IEEEauthorblockA{\textit{Department of Automation} \\
\textit{Tsinghua University}\\
Beijing, China \\
shi-xiang@tsinghua.edu.cn}
\and
\IEEEauthorblockN{5\textsuperscript{th} Fang Deng}
\IEEEauthorblockA{\textit{School of AI} \\
\textit{Beijing Institute of Technology}\\
Beijing, China \\
dengfang@bit.edu.cn}
 
}

\maketitle

\begin{abstract}
In Robotic Mobile Fulfillment Systems (RMFS), joint optimization of order assignment and rack selection (JOARS) is critical to picking efficiency. However, dynamic order volumes and workstation capacities give rise to distinct picking demand scenarios, while most existing methods are designed for a specific scenario and lack generalizability. To address this limitation, this paper proposes a two-stage LLM-driven generalized framework for JOARS. The first stage adaptively generates initial assignment solutions for both full-orders and partial-orders assignment scenarios through an agentic reasoning process. The second stage deterministically verifies candidate solutions, attempts LLM-based repair when violations are detected, and improves only verified solutions. Experiments on 50 test cases grouped into 10 configurations across two scenarios show that every final output passed deterministic verification.
\end{abstract}

\begin{IEEEkeywords}
robotic mobile fulfillment systems, large language models, joint optimization of order assignment and rack selection
\end{IEEEkeywords}

\section{Introduction}

In recent years, the rapid development of e-commerce has posed enormous challenges to warehousing systems. The traditional ``person-to-goods'' picking model is labor-intensive and inefficient, making it difficult to adapt to fast-growing business demands. The adoption of robotic mobile fulfillment systems (RMFS) has significantly improved picking efficiency~\cite{1,2,3}. In RMFS, upstream orders are first assigned to individual picking workstations; subsequently, racks are selected, allocated to corresponding workstations, and then transported by robots to supply the goods required by the assigned orders. In this picking process, the joint optimization of order assignment and rack selection (JOARS) directly affects the operational efficiency of RMFS.

In actual RMFS operations, order volume varies over time, giving rise to two picking-demand scenarios with different decision requirements. In the partial-orders assignment scenario, typically encountered during peak periods, the number of pending orders exceeds the aggregate workstation capacity. The problem therefore involves the joint selection of a subset of orders, their assignment to workstations, and the corresponding rack selection. In the full-orders assignment scenario, all pending orders must be assigned, while the workload of each workstation must remain within its lower and upper capacity bounds. Existing studies generally formulate and solve one of these scenarios under fixed operating assumptions. For example, Shi et al.~\cite{5} address all-order assignment with workstation capacity intervals using critical-rack reduction and a hybrid heuristic, whereas Valle and Beasley~\cite{6} consider order backlog through a two-stage optimization approach. Other methods similarly develop models or algorithms for specific JOARS variants~\cite{4,7,8,9}. Consequently, changes in the demand scenario may require reformulating the model or redesigning the solution procedure. This motivates a common LLM-driven workflow that uses structured constraints and violation feedback to generate, repair, and improve candidate solutions for both scenarios, reducing reliance on separately designed scenario-specific search and repair operators. A deterministic verifier checks feasibility and controls solution acceptance. The main distinction lies in cross-scenario workflow adaptability, with solution quality evaluated empirically rather than guaranteed theoretically.

The rapid development of large language models (LLMs) provides a new path for solving such scenario-generalized problems. Yang et al.~\cite{10} proposed the OPRO framework, which guides the LLM to iteratively generate optimized solutions based on historical solutions and their scores by designing meta-prompts. Jiang et al.~\cite{11} treated combinatorial optimization problems as pure text generation tasks and proposed a two-stage training strategy combining supervised fine-tuning with feasibility-optimality-aware reinforcement learning. Iklassov et al.~\cite{12} proposed the SGE strategy, using prompts to guide the LLM to autonomously generate multiple thought trajectories and decompose task execution. Kuroki et al.~\cite{13} proposed the LAPPI interactive framework, which transforms users' vague preferences into solvable problems and then invokes external solvers to generate feasible solutions. However, these studies mainly focus on the automatic modeling or solving of classical combinatorial optimization problems and have not yet addressed complex multi-constraint problems such as the JOARS problem.

JOARS is challenging because order selection, order-to-workstation assignment, and rack selection are mutually dependent. The selected and assigned orders determine each workstation's SKU demand, while shared rack inventories couple resource allocation across workstations. Strict per-SKU balance and capacity constraints make many locally attractive decisions infeasible, motivating the two-stage framework described below.

To address the above issues, this paper proposes a two-stage LLM-driven generalized framework for the JOARS problem, with three main contributions:
\begin{enumerate}
\item A two-stage LLM-driven framework integrates agentic reasoning-based generation with a post-optimization mechanism, providing a common solution workflow for both full-orders and partial-orders assignment scenarios.
\item A four-step prompt strategy is designed to guide agentic reasoning for initial solution generation. With no scenario-dependent branches, it guides the LLM to generate initial assignments for both scenarios from a common set of input constraints.
\item A post-optimization mechanism is developed. Deterministic verification provides precise violation feedback, while infeasible solution repair and iterative improvement are both executed by the LLM via structured prompts, enabling targeted feasibility repair and verified objective improvement.
\end{enumerate}

\section{Problem Description}

The JOARS problem is formally defined as follows. Consider a set of pending orders, each of which includes multiple stock keeping units (SKUs) with positive integer demands. Goods are stored on movable racks. Each rack holds multiple SKU types with positive integer inventory. A shared storage policy is adopted: the same SKU can be distributed across multiple racks, and the total inventory of each SKU is sufficient to meet all order demands. Multiple picking workstations are given, each with an order processing capacity limit. All racks can be transported to any workstation, and one rack can serve different workstations sequentially.

\begin{figure}[t]
\centering
\includegraphics[width=\columnwidth]{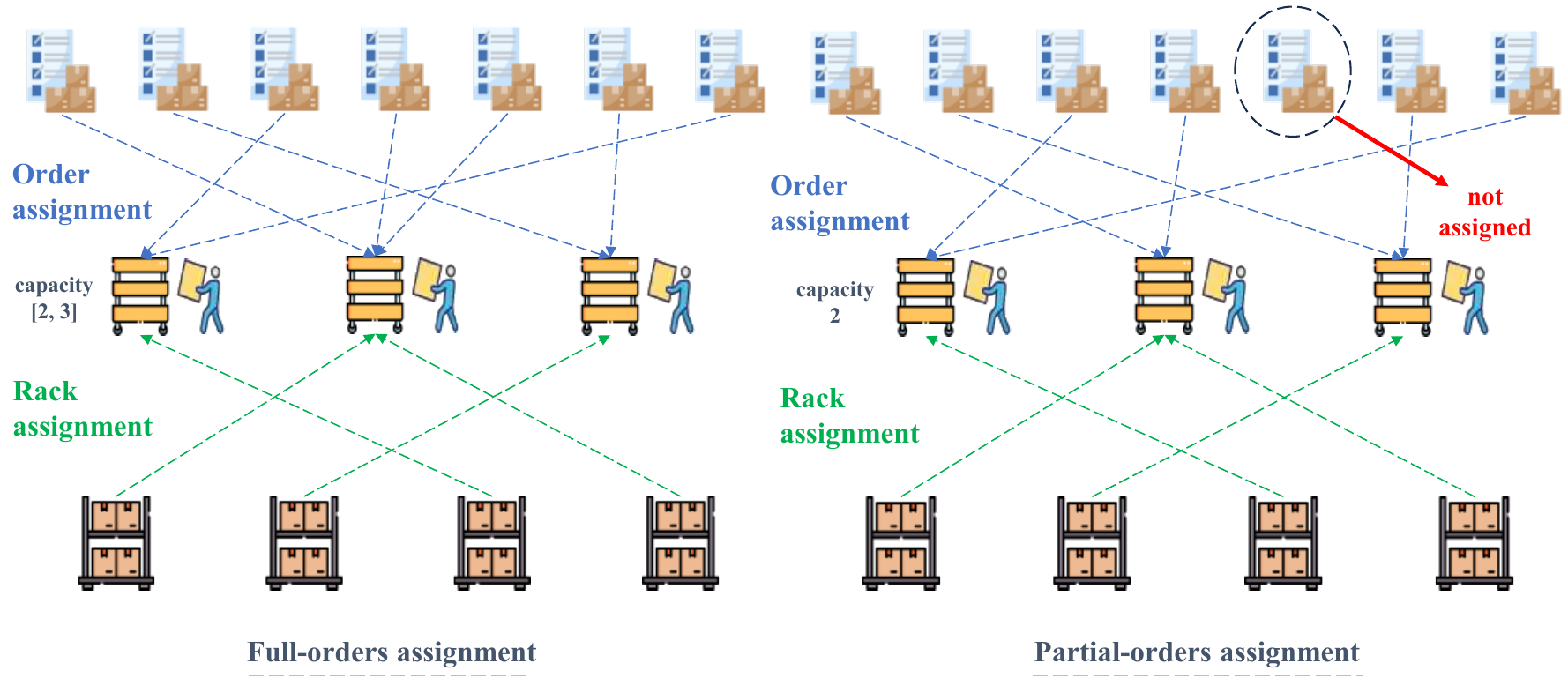}
\caption{Illustration of the two picking demand scenarios in the JOARS problem}
\label{fig1}
\end{figure}

As shown in Fig.~\ref{fig1}, the JOARS problem has two picking demand scenarios determined by the relationship between the total order count and the total workstation capacity:
\begin{itemize}
\item Full-orders assignment scenario: The total pending orders do not exceed the sum of all workstations' capacity upper limits. Each order must be assigned to exactly one workstation, and each workstation's order count must fall between its lower and upper capacity bounds.
\item Partial-orders assignment scenario: The total pending orders exceed the sum of all workstations' capacity upper limits. Only a subset of orders is assigned. Each order is assigned to at most one workstation, and each workstation's order count equals its upper limit.
\end{itemize}

The JOARS problem consists of assigning orders to workstations and selecting matching racks to satisfy all SKU demands of the assigned orders, subject to the following constraints:
\begin{enumerate}
\item Order assignment uniqueness: Each order is assigned to at most one workstation.
\item Workstation capacity constraint: Each workstation's order count must meet the capacity limits of its corresponding scenario.
\item Intra-workstation supply-demand balance: For each SKU, the total demand of orders at a workstation must strictly equal the total supply from its assigned racks; no shortage or surplus is allowed.
\item Rack inventory constraint: The total quantity of any SKU allocated from one rack to all workstations must not exceed the rack's original inventory.
\end{enumerate}

The optimization objective is to minimize the total rack visits, i.e., the total number of rack--workstation assignments. This metric directly reflects robot transportation workload; reducing it lowers operational costs and improves picking efficiency.

\section{Two-Stage LLM-Driven Generalized Framework}

\begin{figure}[t]
\centering
\includegraphics[width=\columnwidth]{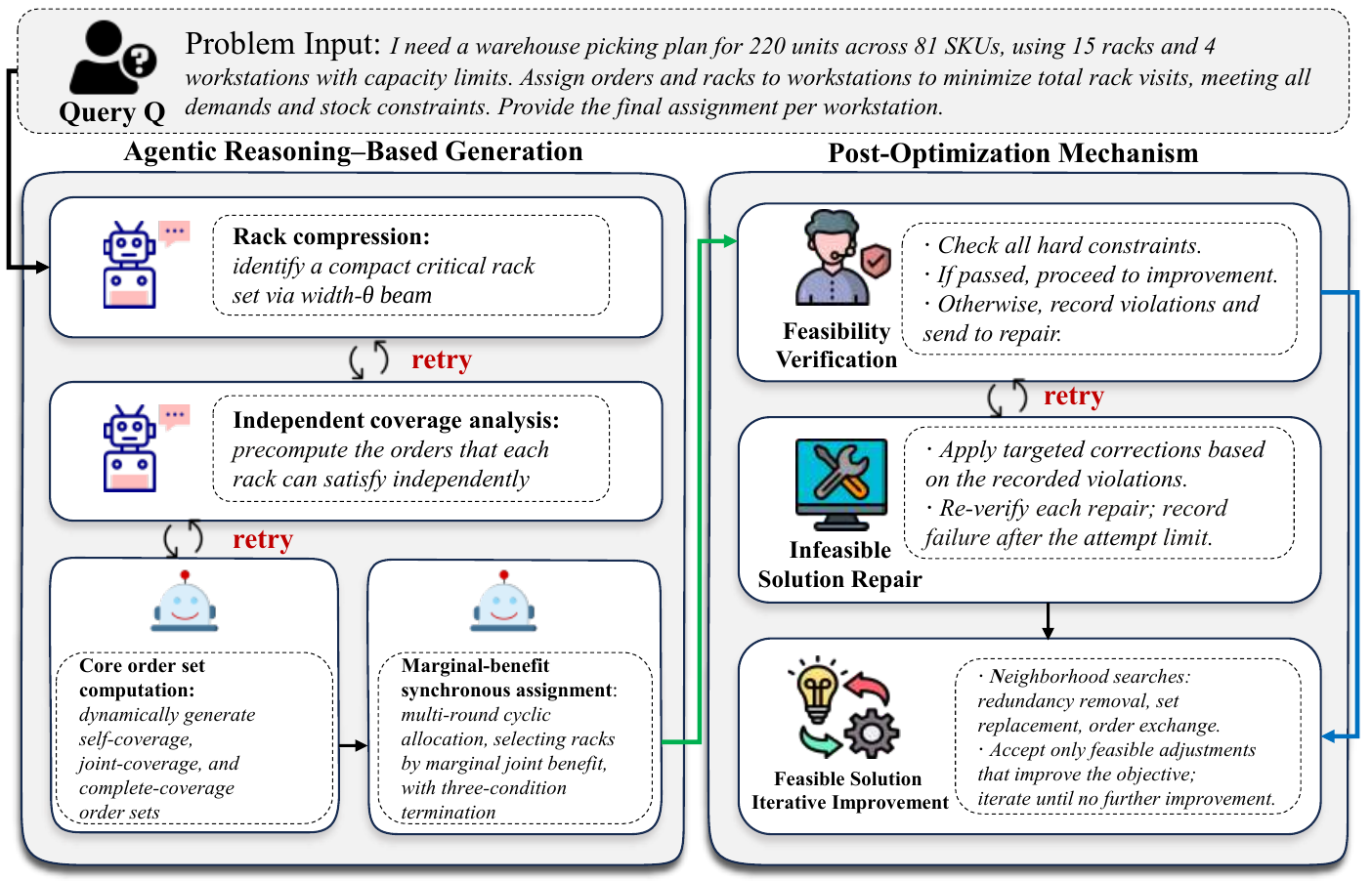}
\caption{A two-stage LLM-driven generalized framework with agentic reasoning-based generation and post-optimization mechanism}
\label{fig2}
\end{figure}

To address the above problem, this paper proposes a two-stage LLM-driven generalized framework. The first stage performs generalized initial solution generation via agentic reasoning, where a four-step prompt strategy guides the LLM to adaptively output initial solutions for both full-orders and partial-orders assignment scenarios. The second stage implements a post-optimization mechanism that sequentially executes feasibility verification, infeasible solution repair and feasible solution iterative improvement. Through an iterative pipeline of verification, feedback, and targeted adjustment, the framework accepts only verified solutions and retains only feasible changes that reduce the objective. The complete two-stage framework is shown in Fig.~\ref{fig2}.

\subsection{Stage 1: Agentic Reasoning-Based Initial Solution Generation}

To accommodate both picking demand scenarios, this stage performs agentic reasoning through a four-step prompt strategy: rack compression, independent coverage analysis, core order set computation, and marginal-benefit synchronous assignment. The strategy adopts a rule framework with no scenario-specific branches and a three-condition termination loop. The same rule framework is applied to both scenarios, with the input
capacity constraints determining the corresponding assignment requirements.

\textit{1) Rack compression} 

A critical rack set covering all orders' SKU demands is identified from the original rack collection to reduce the candidate pool for the remaining Stage-1 steps. A layered beam search with width $\theta$ incrementally expands the rack set, where the state index $t$ denotes the number of selected racks. Starting from an empty set and the aggregate remaining demand, states are processed layer by layer in ascending order of $t$. In each layer, an unselected rack is tentatively added to each retained state, and the remaining SKU demand is updated by subtracting its inventory and truncating negative values to zero. Four simplification rules are applied: Rule I removes zero-demand SKUs at initialization; Rule II eliminates racks with no effective inventory for the current remaining demand; Rule III removes duplicate rack combinations before beam pruning; and Rule IV prioritizes racks covering more remaining SKU types. The resulting states are ranked by total remaining demand and then by the number of remaining SKU types, both in ascending order, and only the top $\theta$ states are retained. The first zero-demand state retained by the width-$\theta$ beam is returned as a compact critical rack set, without asserting global minimum cardinality. Both scenarios use all-order demand to construct the Stage-1 candidate pool. In the partial-order scenario, this conservative preprocessing may exclude a rack--order combination that is optimal for a particular order subset, although Stage-2 set replacement over the original rack set $R$ mitigates the rack-side restriction.

\begin{figure}[t]
\centering
\includegraphics[width=\columnwidth]{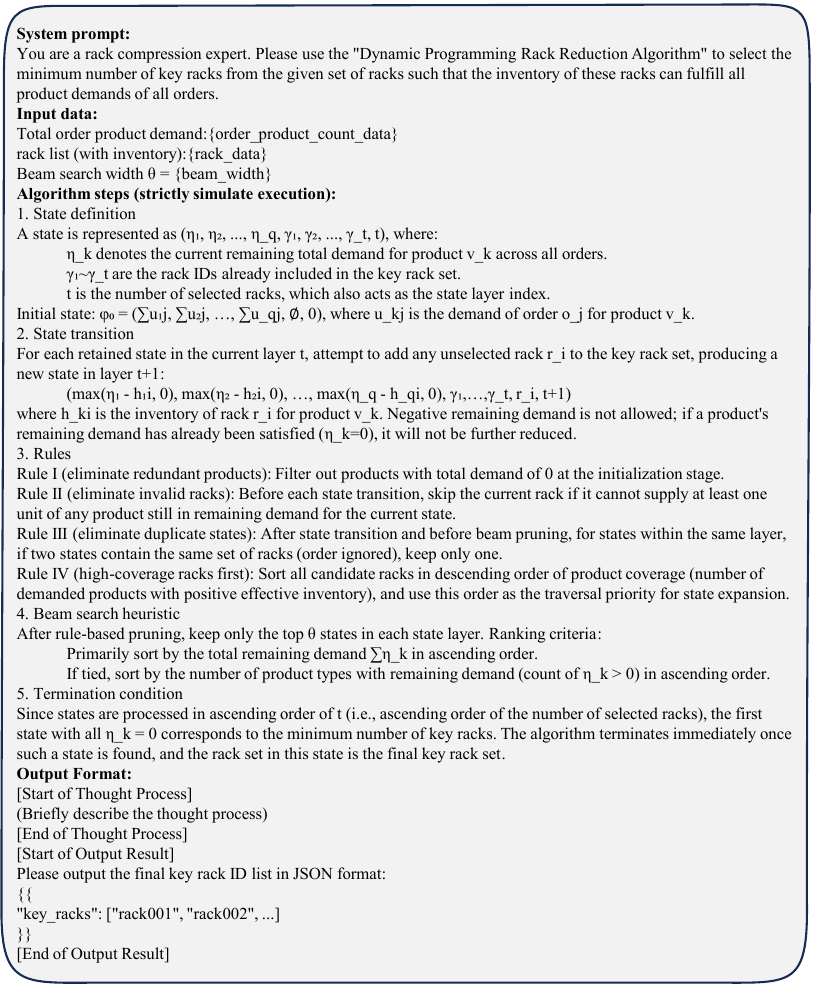}
\caption{Complete prompt description for rack compression}
\label{fig3}
\end{figure}

The complete prompt description for rack compression is illustrated in Fig.~\ref{fig3}.

\textit{2) Independent coverage analysis} 

For each critical rack, the subset of orders that it can fully satisfy independently is precomputed as a static attribute mapping. All orders are traversed per rack: an order is marked as self-coverable if the rack's original inventory meets all its SKU demands. No order is removed from the global order pool, so one order can belong to the self-coverage sets of multiple racks. During subsequent assignment, the self-coverage set of a candidate rack is dynamically extracted, including only unassigned orders. For racks serving multiple workstations, available inventory per workstation is calculated based on the rack's global remaining inventory; marginal benefit is uniformly defined as the count of newly coverable unassigned orders after adding the candidate rack. Finally, a mapping from racks to their self-coverage order sets is constructed and output.

\textit{3) Core order set computation} 

In each assignment round, three order sets are dynamically computed for the candidate rack based on global remaining inventory:
\begin{itemize}
\item {Self-coverage order set}: Extracted from the independent coverage mapping, containing unassigned orders fully satisfiable by the rack's remaining inventory alone.
\item {Joint-coverage order set}: Selected from unassigned orders fully coverable by the combined inventory of the workstation's existing racks and the candidate rack. Priority is given to newly covered orders (not coverable by existing racks alone). Selected orders are sorted in descending order by SKU type count, not exceeding the workstation's remaining capacity, and total demand per SKU must not exceed the combined remaining inventory.
\item {Complete-coverage order set}: A priority list built for tie-breaking when marginal benefits are equal. Priority is given to self-coverage orders (sorted by order index in ascending order), followed by other self-coverable orders (sorted in ascending order by SKU type count, then by total demand). Each order is tentatively added; if the rack's remaining inventory can satisfy it, it is included and the corresponding inventory is tentatively deducted. The total order count in the set does not exceed the workstation's remaining capacity.
\end{itemize}

\textit{4) Marginal-benefit synchronous assignment} 

Multi-round cyclic assignment proceeds in workstation index order. At initialization, all order and rack sets are empty, each workstation's remaining capacity is set from inputs, and each rack's global remaining inventory is initialized to its original value. In each round, if a workstation has zero remaining capacity, it is skipped; otherwise, for each candidate rack not yet assigned to the current workstation, we compute its self-coverage, joint-coverage, and complete-coverage order sets. Marginal benefit is defined as the number of newly covered orders in the joint coverage set, excluding double-counted self-coverage orders. The rack with the largest marginal benefit is selected with ties broken by the larger complete-coverage set. Racks with empty sets are skipped. Order assignment follows three priorities: newly covered joint-coverage orders first, then remaining self-coverage orders, and finally complete-coverage orders up to remaining capacity. The workstation's rack set, order set and remaining capacity are then updated, corresponding inventory is deducted from the rack's global remaining inventory, and the global assigned order set is updated. The loop terminates if any of the three conditions is met: (1) all orders are allocated; (2) all workstations reach capacity upper limits; (3) no new order or rack is added in the current round. Early termination within a single round is not allowed. After the loop, cross-workstation migration rebalances orders and adjusts rack assignments to address capacity violations.

To ensure reasoning stability and avoid error accumulation, we verify intermediate results after the first two key steps: rack compression and independent coverage analysis. Specifically, we check full demand coverage by the critical rack set, validate each rack's self-coverable order set against its original inventory, and detect redundancy or omission. Failed verification triggers local regeneration or correction instead of waiting for final repair. After the assignment stage, final verification checks order uniqueness,
the required number of assigned orders under the applicable scenario,
workstation capacity, per-SKU supply-demand balance, and global rack
inventory constraints. This ``verify early, correct early'' strategy reduces subsequent allocation risks and enhances overall prompt chain reliability.

\subsection{Stage 2: Post-Optimization Mechanism}

The initial assignment generated by Stage 1 may violate constraints or exhibit suboptimal quality due to the probabilistic nature of LLMs. To address this issue, we design an LLM-driven post-optimization mechanism, with deterministic feasibility verification as the feedback module. Both infeasible solution repair and feasible solution iterative improvement are executed by the LLM via structured prompts. This section formalizes each module with precise notation and implementation logic.

\textit{1) Notation and Problem Representation} 

Let the assignment solution obtained from the first stage be denoted by:
\begin{equation}
S = \{(\nu_l, \phi_l, c_l) \mid l \in W\}
\label{eq:assignment}
\end{equation}
where $W=\{1,\ldots,L\}$ denotes the set of workstations; $\nu_l \subseteq O$ denotes the set of orders assigned to workstation $l$, with $O=\{1,\ldots,N\}$; $\phi_l \subseteq R$ denotes the set of racks assigned to workstation $l$, with $R=\{1,\ldots,M\}$; and $c_l=(c_l^{(r,k)})_{r\in R,k\in K}$ records the amount of SKU $k$ supplied by rack $r$ to workstation $l$, where $K$ denotes the set of all SKU types. For notational convenience, $c_l^{(r,k)}=0$ whenever $r\notin\phi_l$.

For each workstation $l$ and SKU $k$, the total demand is:
\begin{equation}
D_{l,k} = \sum_{o \in \nu_l} d_{o,k}
\label{eq:demand}
\end{equation}
where $d_{o,k}$ denotes the demand of order $o$ for SKU $k$. The original inventory of rack $r$ for SKU $k$ is $H_{r,k}$. The primary optimization objective is to minimize the total number of rack visits:
\begin{equation}
Z(S) = \sum_{l \in W} |\phi_l|
\label{eq:objective}
\end{equation}

\textit{2) Feasibility Verification} 

Feasibility verification is a deterministic procedure that checks whether solution $S$ satisfies all hard constraints. The verification rules are restated in natural language below, consistent with our computational implementation.

\begin{itemize}
\item {Constraint 1: Order assignment uniqueness.} Ensures no order is assigned to more than one workstation. For the full-orders assignment scenario, all orders must be assigned to exactly one workstation; for the partial-orders assignment scenario, the total number of assigned orders equals the sum of all workstation capacities.
\item {Constraint 2: Workstation capacity.} Ensures each workstation's order count conforms to its scenario rule: falling between its lower and upper capacity bounds for full-orders assignment, and exactly equal to its fixed capacity for partial-orders assignment.
\item {Constraint 3: Intra-workstation supply-demand balance.} Ensures total demand of each SKU at a workstation is strictly matched by total supply from its assigned racks, with no shortage or surplus.
\item {Constraint 4: Rack inventory constraint.} Ensures the cumulative quantity of any SKU taken from one rack across all workstations does not exceed the rack's original inventory.
\end{itemize}

Let the set of violated constraints be
\begin{equation}
E(S) = \{ e_1, e_2, \ldots, e_m \}
\label{eq:violations}
\end{equation}

The verification function is defined as
\begin{equation}
\text{Verify}: S \mapsto E(S)
\label{eq:verify}
\end{equation}

The verification module collects all violated rules into a violation record $E(S)$. If $E(S)$ is empty, the solution is feasible and proceeds to the improvement module; otherwise, it is sent to the repair module. Its structured output provides accurate violation feedback to guide the subsequent LLM-based repair.

\textit{3) Infeasible Solution Repair} 

When $E(S) \neq \emptyset$, we embed the current solution and violation record into a repair prompt, guiding the LLM to generate a corrected solution with minimal changes to the original structure. The underlying optimization idea is to find a repaired solution $S'$ that is as close as possible to $S$ while eliminating all violations.

Define a perturbation distance between two solutions as the scale of changed assignments:
\begin{equation}
\begin{split}
\Delta(S,S') = & \sum_{l \in W} \left( |\nu_l \triangle \nu'_l| + |\phi_l \triangle \phi'_l| \right) \\
& + \sum_{l \in W} \sum_{r \in R} \sum_{k \in K} \left| c_l^{(r,k)} - c_l'^{(r,k)} \right|
\end{split}
\label{eq:distance}
\end{equation}
where $\triangle$ denotes symmetric difference. The repair problem is abstractly formulated as:
\begin{equation}
\begin{array}{ll}
\min\limits_{S'} & \Delta(S,S') \\
\text{s.t.} & E(S') = \emptyset, \\
& S' \text{ satisfies constraints 1--4}
\end{array}
\label{eq:repair}
\end{equation}
This formulation is only a conceptual formalization of the repair problem, intended to express the optimization intention of preserving the original solution structure.

In practice, we feed violation types and the current solution structure to the LLM, guiding it to generate repairs via rule-based strategies. The LLM is instructed to perform repairs by violation type:
\begin{itemize}
\item {Supply-demand imbalance}: Supplement racks with residual inventory or transfer orders that consume the imbalanced SKU to another workstation.
\item {Rack inventory overuse}: Reduce the supplied quantities, prioritizing deductions from racks added last, and reassign the uncovered demand to other racks.
\item {Duplicate order assignment}: Retain the order at one workstation and remove it from all others.
\item {Order assignment shortfall}: Add unassigned orders to workstations with remaining capacity until the scenario-specific assignment requirement is met.
\item {Capacity violation}: Rebalance orders across workstations through cross-workstation migration.
\end{itemize}

The repaired solution $S'$ is then re-verified. If it remains infeasible, the process repeats with the updated violation record $E(S')$, up to a maximum of $T_{\mathrm{repair}}$ iterations. If $E(S') \neq \emptyset$ after these iterations, the run is recorded as failed, and no solution is passed to iterative improvement or reported as a valid output.

\textit{4) Feasible Solution Iterative Improvement} 

Once a feasible solution $S^{(0)}$ is obtained, iterative local search is applied to reduce the objective $Z(S)$. Let $S^{(t)}$ denote the incumbent solution at iteration $t$. The acceptance criterion is:
\begin{equation}
S^{(t+1)} =
\begin{cases}
S' & \text{if } S' \text{ is feasible and } Z(S') < Z(S^{(t)}), \\
S^{(t)} & \text{otherwise}.
\end{cases}
\label{eq:acceptance}
\end{equation}
The procedure terminates when no improving move is found within one full iteration or the maximum iteration count $T_{\text{opt}}$ is reached.

This iterative improvement module is also LLM-driven. Three predefined neighborhood operations bound the search space, and only feasible moves that reduce the objective are accepted:
\begin{itemize}
\item {Redundancy removal}: Remove dispensable racks from each workstation and reallocate supplies while maintaining demand satisfaction.
\item {Set replacement}: Substitute each workstation's rack set with a smaller feasible set, prioritizing unused racks from the original rack set $R$, including those outside the Stage-1 critical set.
\item {Order exchange}: Move hard-to-replace orders to other workstations with minimal extra racks; accepted only if total rack visits decrease and all constraints hold.
\end{itemize}

The LLM cycles through the three operations sequentially. The process terminates when no improvement is found in one full round or the preset iteration limit is reached.

\section{Experiments}

We conduct experiments on 50 test cases grouped into 10 configurations, covering two scenarios and multiple scales. All experiments are implemented in Python 3.13 on an AMD Ryzen 7 5800H CPU and 16GB RAM. The LLM used is GPT-5, with temperature set to 0, beam search width $\theta = 10$, maximum repair iterations set to 2, and maximum improvement rounds set to 3.

\subsection{Instance Generation and Parameter Settings}

We define 10 instance configurations that vary in order count, rack count, SKU types, and workstation count. For each configuration, we generate 5 independent test cases with identical scale parameters but different SKU distributions, demand quantities, and inventory allocations. The detailed scale parameters are listed in Table~\ref{tab1}. The Capacity column follows two formats: for the full-orders assignment scenario (Configurations 1--5), each workstation's capacity falls between its lower and upper capacity bounds; for the partial-orders assignment scenario (Configurations 6--10), it is a single fixed value, as each workstation must be filled exactly to its capacity upper limit.

\begin{table}[htbp]
\caption{Scale Parameters of the 10 Instance Configurations}
\centering
\setlength{\tabcolsep}{5pt} 
\begin{tabular}{|c|c|c|c|c|c|}
\hline
No. & Orders & Racks & SKU Types & Workstations & Capacity \\
\hline
1 & 20 & 6 & 50 & 2 & [2, 20] \\
2 & 20 & 8 & 80 & 4 & [2, 10] \\
3 & 20 & 10 & 50 & 2 & [2, 20] \\
4 & 50 & 18 & 80 & 4 & [5, 20] \\
5 & 50 & 24 & 150 & 2 & [5, 30] \\
6 & 20 & 6 & 50 & 2 & 5 \\
7 & 20 & 10 & 50 & 2 & 5 \\
8 & 50 & 18 & 80 & 4 & 5 \\
9 & 50 & 24 & 150 & 2 & 10 \\
10 & 100 & 36 & 150 & 2 & 10 \\
\hline
\end{tabular}
\vspace{2pt}
\parbox{\columnwidth}{%
\raggedright
\footnotesize\textit{Note:} Configurations 1--5 correspond to full-orders assignment, with workstation capacities defined by lower and upper bounds; Configurations 6--10 correspond to partial-orders assignment, where each workstation must be filled to its fixed capacity.
}
\label{tab1}
\end{table}

The number of orders ranges from 20 to 100, the number of racks ranges from 6 to 36, the number of SKU types ranges from 50 to 150, and the number of workstations is set to 2 or 4. All test cases are generated following standardized randomized rules: each order randomly contains a subset of SKUs with positive integer demands; each rack stores a random subset of SKUs with positive integer inventory. We ensure that the total inventory of every SKU across all racks is sufficient to cover the total demand of all orders in each test case. The evaluation metric is the total number of rack visits.

\subsection{Experimental Results and Analysis}

To reduce the influence of individual random samples, we evaluate the proposed framework on five test cases for each of the ten configurations and report the average number of rack visits. Gurobi is used to obtain the exact optimum for each test case, and the corresponding average is taken as the reference value. The optimality gap is calculated as:
\begin{equation}
\text{Gap} = \frac{\overline{V}_{\text{method}} - \overline{V}_{\text{solver}}}{\overline{V}_{\text{solver}}} \times 100\%
\label{eq:gap}
\end{equation}
where $\overline{V}_{\text{method}}$ and $\overline{V}_{\text{solver}}$ denote the average rack visits obtained by the proposed framework and Gurobi, respectively, over the five test cases in each configuration. Table~\ref{tab2} reports the average rack visits and optimality gaps for the ten configurations. 

\begin{table}[t]
\caption{Average Rack Visits of the Proposed Framework and Gurobi}
\centering
\setlength{\tabcolsep}{2pt} 
\begin{tabular}{|c|c|c|c|}
\hline
No. & Our Method (avg) & Gurobi Optimal (avg) & Average Gap (\%) \\
\hline
1 & 2 & 2 & 0.0 \\
2 & 4 & 4 & 0.0 \\
3 & 2 & 2 & 0.0 \\
4 & 4 & 4 & 0.0 \\
5 & 2.6 & 2.4 & 8.3 \\
6 & 2 & 2 & 0.0 \\
7 & 3.8 & 3.8 & 0.0 \\
8 & 5.6 & 5.6 & 0.0 \\
9 & 3.4 & 3.4 & 0.0 \\
10 & 7.2 & 6.6 & 9.1 \\
\hline
\end{tabular}
\label{tab2}
\end{table}

As shown in Table~\ref{tab2}, the proposed framework achieves zero average gaps in Configurations 1--4 and 6--9 under both assignment scenarios. Configurations 5 and 10 exhibit average gaps of 8.3\% and 9.1\%, respectively. Across all 50 test cases, no run reached the predefined failure condition, and every final output passed deterministic verification. These results support the applicability of the complete framework to the two tested assignment scenarios.

\section{Conclusion}

This paper studies the JOARS problem in RMFS and proposes a two-stage LLM-driven generalized framework. The first stage employs agentic reasoning to generate initial assignments for both full-orders and partial-orders assignment scenarios, guided by a four-step prompt strategy. The second stage adopts a post-optimization mechanism composed of feasibility verification, infeasible solution repair and feasible solution iterative improvement. Across 50 test cases grouped into 10 configurations, every final output passed deterministic verification, and the framework matched or remained close to the Gurobi reference. Future work will investigate order-subset-aware rack compression for the partial-order scenario and extend the framework to more complex RMFS joint optimization scenarios involving task scheduling and rack repositioning.

\end{document}